\documentclass[11pt]{article}
\usepackage{elasticreport}
\usepackage{subcaption}
\usepackage{placeins}
\usepackage{cleveref}

\makeatletter
\newcommand{\bstctlcite}[1]{%
  \if@filesw\immediate\write\@auxout{\string\citation{#1}}\fi}
\makeatother

\urldef{\codeurl}\url{https://github.com/MingX1ao/DexGenTransfer}
\renewcommand{\ReportTitle}{%
  DexGenTransfer: Cross-Embodiment\\
  Dexterous Grasp Generation with\\
  Training-Free Interaction Adaptation}
\renewcommand{\ReportShortTitle}{DexGenTransfer}
\renewcommand{\ReportAuthors}{%
  Junhao Wang$^{1}$, Jianshu Hu$^{1}$, Shuguang Li$^{2}$, Xiao Li$^{1}$, and Yutong Ban$^{1,*}$}
\renewcommand{\ReportAffiliations}{%
  \footnotesize
  $^{1}$Shanghai Jiao Tong University, Shanghai, China.\\[3pt]
  $^{2}$Tsinghua University, Beijing, China.\\[3pt]
   E-mail: yban@sjtu.edu.cn.}

\renewcommand{\ReportContact}{}

\renewcommand{\ReportLinks}{The source code is publicly available at \codeurl.}

\renewcommand{\ReportKeywords}{Grasping; Multifingered Hands; Contact Modeling}

\hypersetup{
  pdftitle={DexGenTransfer: Cross-Embodiment Dexterous Grasp Generation with Training-Free Interaction Adaptation},
  pdfauthor={Junhao Wang, Jianshu Hu, Shuguang Li, Xiao Li, and Yutong Ban}
}

\begin{document}
\bstctlcite{refs_control}
\MakeReportTitle

\begingroup
\makeatletter
\renewcommand{\thefootnote}{}
\renewcommand{\@makefntext}[1]{\noindent#1}
\footnotetext{%
  \footnotesize\color{ElasticGray}%
  This work has been submitted to the IEEE for possible publication.
  Copyright may be transferred without notice, after which this version
  may no longer be accessible.%
}
\makeatother
\endgroup

\begin{reportabstract}
Cross-embodiment dexterous grasping requires accommodating morphological differences among different robotic hands.
Existing methods are often tied to a specific hand or require hand-specific training, limiting their applications on new hands.
We present a cross-embodiment grasp generation framework named DexGenTransfer that uses hand Model with Articulated and Non-rigid defOrmations (MANO) as a canonical hand representation.
Given a partial object point cloud, a conditional variational autoencoder (CVAE) with a diffusion decoder generates a MANO grasp. A training-free adaptation pipeline transfers it to a target hand through semantic-landmark fitting and finger-level contact refinement.
Across four object datasets and five robotic hands, DexGenTransfer achieves competitive static grasp quality and consistently higher grasp-and-lift success rate than hand-specific baselines, with the best hand reaching an average success rate of 72.10\%. 
We further show that DexGenTransfer enables zero-shot transfer of a gripper policy trained on a single cracker box to 24 unseen objects.
Real-robot experiments further demonstrate training-free deployment, achieving a grasp success rate of 76\%.
\end{reportabstract}

\section{INTRODUCTION}

Dexterous grasping is fundamental to enabling robots to perform complex manipulation tasks.
Compared with grippers, dexterous hands can establish richer contacts and adapt to diverse object geometries. However, their grasps are determined by the 6D pose of the wrist and high degree of freedom joints, resulting in an enormous search space for stable grasps~\cite{Aude2019, Newbury2023, Song2025, Li2026}.
More importantly, robotic hands differ substantially in their joint topologies, finger proportions, and ranges of motion.
A grasping system that generalizes to unseen objects and new robotic hands without requiring large-scale data is needed.

Existing grasping methods can mainly be divided into three categories according to their grasp representations.
Robot-centric methods directly predict wrist poses and joint angles~\cite{Wang2022DexGraspNet, Xu2023UniDexGrasp, Weng2024DexDiffuser, Zhang2024DexGraspNet, Zhong2025DexGraspAnything} conditioned on object observation and robot state. 
However, their prediction space is tied to the kinematic configuration of a specific hand. Object-centric methods use contact points, contact maps, or object affordances as intermediate representations~\cite{Li2023Contact2Grasp, Li2023GenDexGrasp, Zhao2024GrainGrasp, Mandikal2021Object-centric-Affordances}, thereby decoupling grasp intent from the hand joint space.
However, recovering a complete grasp from these representations requires a good initial posture.
Interaction-centric methods further describe the robot and object jointly using hand--object interaction relationships~\cite{Wei2025DROGrasp, merand2026goag, fang2025anydexgrasp, Yuan2025CrossDex}, while these methods need data from multiple robotic hands during training to enable cross-embodiment generalization.
Consequently, transferring both the hand shape and fine-grained contact intent to a new robotic hand without additional training remains a challenge.

\begin{figure}[!htbp]
  \centering
  \includegraphics[width=0.83\linewidth]{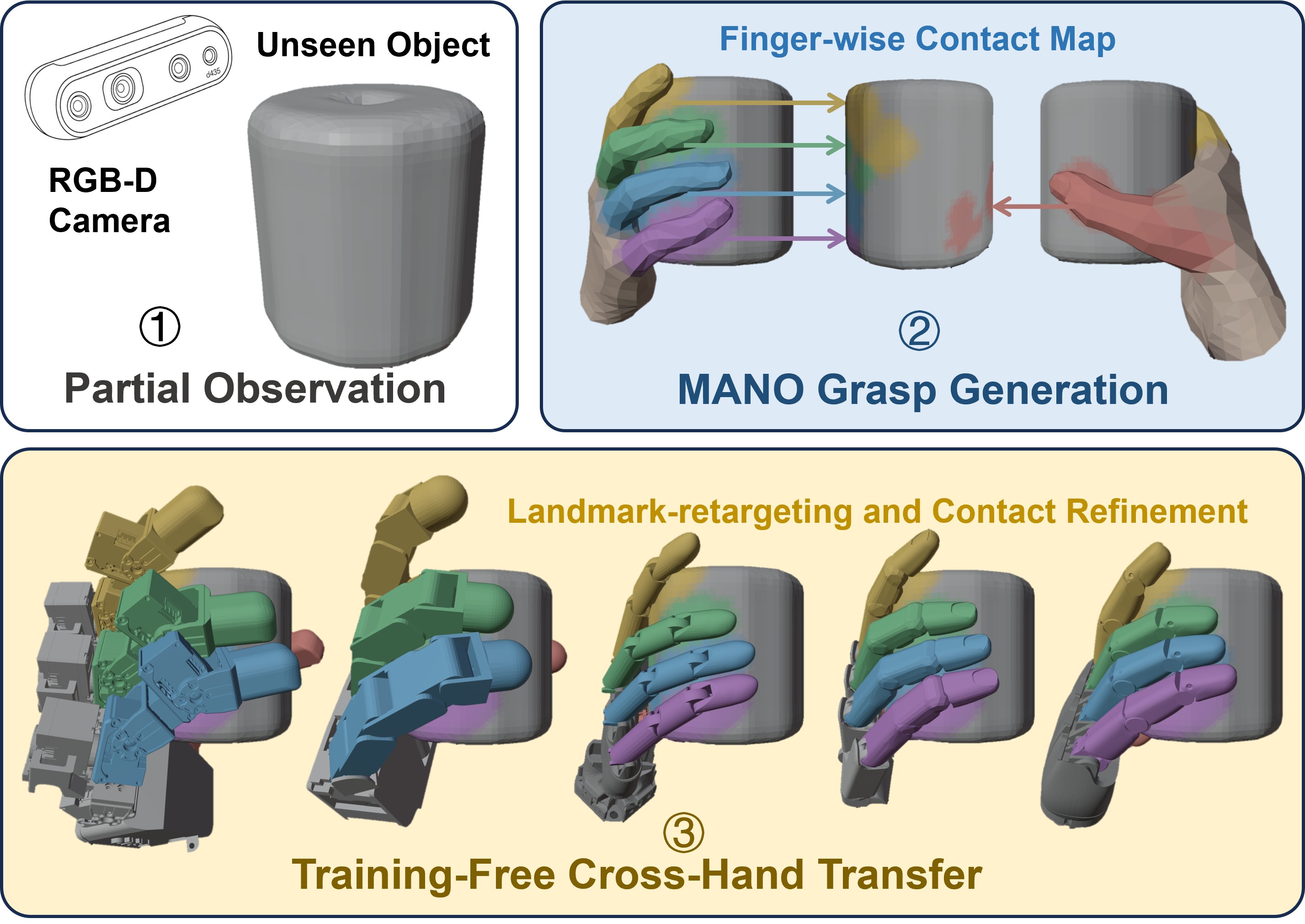}
  \caption{\textbf{Overview of DexGenTransfer.} DexGenTransfer predicts MANO grasp conditioned on partial object point cloud. A training-free method then transfers its intent across different robotic hands.}
  \label{fig:teaser}
\end{figure}

To solve this challenge, we proposed a cross-hand dexterous grasping framework named DexGenTransfer that uses MANO~\cite{Romero2017MANO} as a canonical hand representation, providing a shared grasp initialization for different robotic hands.
Given a partial object point cloud, we first generate a MANO grasp using a CVAE with a diffusion decoder.
We then retarget it to the robotic hand through semantic landmarks, followed by training-free finger-level contact optimization to restore semantics of hand--object interaction.
During inference for a new robotic hand, we only need a kinematic model, semantic landmarks, and an initialization mapping.
We evaluate static quality and grasp-and-lift performance on five robotic hands.
The experimental results demonstrate that the framework achieves competitive performance across hand types.

Moreover, our method allows us to transfer a gripper policy into a dexterous policy.
A typical real-world grasping task generally includes approaching, lifting, transporting, and placing.
Training these capabilities for robots equipped with dexterous hands is hindered by data scarcity~\cite{An2026, qian2026onedemo}.
The primary difference between gripper and hand policies lies in their end-effector control, while the underlying arm control is largely shared.
Leveraging the arm control learned from gripper policies could therefore reduce the amount of data required to learn complete tasks with a dexterous hand.
We also test integrating DexGenTransfer into a frozen gripper policy.
Across 53 different objects, replacing the gripper with a Sharpa Wave hand allows a policy trained on one object generalizing to 24 unseen objects without policy finetuning.

The main contributions of this paper are as follows:

\begin{itemize}
\item We propose DexGenTransfer, a cross-hand dexterous grasping framework.
It enables a single generator to serve robotic hands with different morphologies and kinematic structures.
\item We introduce a gripper-to-dexterous-hand policy transfer within the framework, enabling it to perform complete tasks involving unseen objects.
\item We validate DexGenTransfer through static evaluation and grasp-and-lift experiments on multiple robotic hands, and complete pick-and-place tasks performed by a transferred gripper policy.
\end{itemize}

\section{RELATED WORK}

\subsection{Dexterous Grasp Generation and Contact Modeling}

Dexterous-hand grasps are high-dimensional and multimodal. DexGraspNet~\cite{Wang2022DexGraspNet} synthesizes grasps at scale using a differentiable force-closure metric, while UniDexGrasp~\cite{Xu2023UniDexGrasp} directly generates grasps from point clouds. Subsequent methods introduce stronger geometric conditions: DexDiffuser~\cite{Weng2024DexDiffuser} jointly models wrist poses and joint configurations, DexGraspNet 2.0~\cite{Zhang2024DexGraspNet} uses local geometry for cluttered scenes, and DexGrasp Anything~\cite{Zhong2025DexGraspAnything} and GAGrasp~\cite{Zhong2025GAGrasp} incorporate physical constraints and SE(3)-equivariant generation, respectively. Interaction-centric methods such as DRO-Grasp~\cite{Wei2025DROGrasp} and GOAG~\cite{merand2026goag} instead model hand--object relationships or contact surfaces. Although these methods improve geometric generalization and grasp diversity, their generative models still rely on a specific hand information during training.

Contact-centric methods provide a more explicit description of hand--object interaction. Contact maps and differentiable contact models have been used for iterative grasp refinement~\cite{Li2023GenDexGrasp, Zhao2024GrainGrasp, Liu2023ContactGen, Grady2021ContactOpt}. Contact2Grasp~\cite{Li2023Contact2Grasp} decomposes grasp generation into contact map prediction and pose recovery. ContactGen~\cite{Liu2023ContactGen} further distinguishes contacts associated with different hand regions, and finger-level representations can reduce ambiguity caused by multiple fingers competing for the same object region~\cite{han2026FSAG}. However, contact-based approaches generally require accurate contact targets or a high-quality initial pose. 

Overall, existing generators fail to fully decouple grasp generation from the morphology and kinematics of the executing hand.

\subsection{Cross-embodiment Retargeting and Representation}

Different robotic hands have different kinematic models, making direct joint-level correspondence difficult. Task-space landmark is therefore commonly used in retargeting, including the palm, phalanges, and fingertips. The process is commonly solved through inverse or forward-kinematics optimization~\cite{Yuan2025CrossDex,qin2023anyteleop,Iyer2025OpenTeach,zhao2026DexH2R,ping2026dexarena}. 

Several works learn representations shared across embodiments. GenDexGrasp~\cite{Li2023GenDexGrasp} connects robotic hands through object contact maps, DRO-Grasp~\cite{Wei2025DROGrasp} learns a unified hand--object relationship, and AnyDexGrasp~\cite{fang2025anydexgrasp} maps a hand-agnostic contact-centric representation to hand-specific grasps. Nevertheless, these methods may require multi-hand training data or hand-specific decision models. We instead use MANO as a canonical grasp space, then a training-free transfer is adopted for a new hand.

\section{METHOD}

\subsection{Overview}

\begin{figure}[!htbp]
  \centering
  \includegraphics[width=\textwidth]{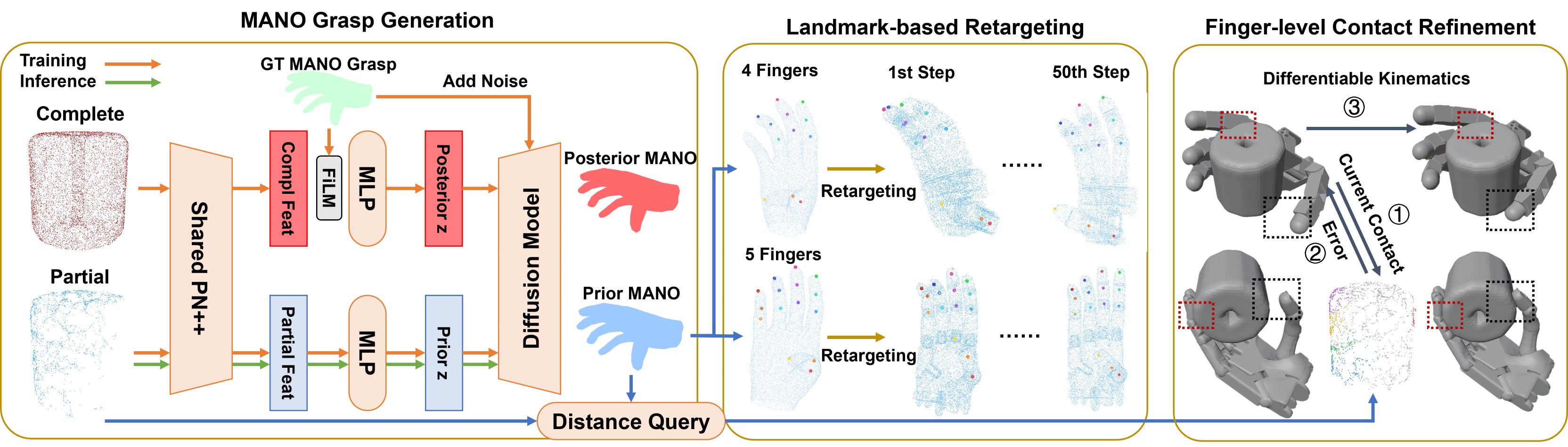}
  \caption{\textbf{Pipeline of DexGenTransfer.} The generator learns posterior and prior MANO grasps from complete and partial object point clouds, respectively, and uses only the prior at inference. Semantic landmarks retarget the MANO grasp to different robotic hands, followed by finger-level contact refinement to reduce penetration (red) and recover contact (black).}
  \label{fig:method}
\end{figure}

Given a partial object point cloud $\mathcal{P}$ observed by an RGB-D camera and a target robotic hand type $\mathcal{H}_{\mathrm{robot}}$, our goal is to generate a grasp $\mathbf{g}_{\mathrm{robot}}=[\mathbf{t}_{\mathrm{robot}},\mathbf{r}_{\mathrm{robot}},\boldsymbol{\theta}_{\mathrm{robot}}]$, which denote wrist translation, orientation, and joint angles, respectively. 
As shown in Fig.~\ref{fig:method}, a MANO grasp is firstly generated from $\mathcal{P}$ (\Cref{subsec:CVAE}).
A semantic-landmark retargeting then transfers the overall configuration (\Cref{subsec:retargeting}) and a finger-level refinement leverages contact semantics to recover fine-grained hand--object contacts (\Cref{subsec:refinement}).
Finally, the resulting grasp is integrated into a frozen gripper policy (\Cref{subsec:gripper2dex}), as shown in Fig.~\ref{fig:gripper2dex}.

\subsection{Object-centered CVAE with Conditional Diffusion Decoder}
\label{subsec:CVAE}

Mapping a partial observation to a grasp is a one-to-many conditional generation problem.
We therefore construct an asymmetric CVAE with a conditional diffusion~\cite{Sohl2015Diffusion} model as its decoder.
The left box of Fig.~\ref{fig:method} shows the network structure. This network outputs MANO grasp:
\begin{equation}
\mathbf{g}_0 = [\mathbf{t},\mathbf{r},\boldsymbol{\theta}].
\end{equation}

This representation provides a unified interface for subsequent cross-hand adaptation.

\subsubsection{Geometry encoding and conditional latent modeling}
We first perform translational normalization using the center of the bounding box of the partial point cloud $\mathcal{P}$ as the origin. Then, features are extracted from the partial point cloud $\mathcal{P}$ and the complete point cloud $\mathcal{O}$ using a shared PointNet++~\cite{Qi2017PN++} encoder $E_{\phi}$, $\mathcal{O}$ is available only during training.
These features are denoted as $\mathbf{c}_{p}=E_{\phi}(\mathcal{P})$ and $\mathbf{c}_{o}=E_{\phi}(\mathcal{O})$. To leverage complete geometry to assist generation from partial observations, we learn a conditional prior and an approximate posterior, respectively:
\begin{equation}
p_{\alpha}(\mathbf{z}_{p}\mid\mathbf{c}_{p})
=\mathcal{N}\!\left(\boldsymbol{\mu}_{p},
\operatorname{diag}(\boldsymbol{\sigma}_{p}^{2})\right),
\end{equation}
\begin{equation}
q_{\beta}(\mathbf{z}_{q}\mid\mathbf{c}_{o},\mathbf{g}_0)
=\mathcal{N}\!\left(\boldsymbol{\mu}_{q},
\operatorname{diag}(\boldsymbol{\sigma}_{q}^{2})\right).
\end{equation}
Here, $\mathbf{z}$ is the latent representation of grasps for a given observation, with two independent multi-layer perceptrons (MLP) predicting the means $\boldsymbol{\mu}$ and log variances $\operatorname{diag}(\boldsymbol{\sigma}^2)$ of these distributions respectively. The prior takes only the observable feature $\mathbf{c}_{p}$ as input. The posterior fuses $\mathbf{c}_{o}$ with the ground-truth grasp $\mathbf{g}_0$ through FiLM~\cite{Perez2017FiLMVR} and is used only during training. 

\subsubsection{Diffusion grasp decoding}
We jointly model $\mathbf{t}$, $\mathbf{r}$, and $\boldsymbol{\theta}$ as the diffusion state. The conditional denoising network $D_{\omega}$, which is a U-Net~\cite{Ronneberger2015Unet}, takes the noisy grasp $\mathbf{g}_{\tau}$, timestep encoding $\tau$, $\mathbf{c}$ and $\mathbf{z}$ as input, and predicts the added noise:
\begin{equation}
\widehat{\boldsymbol{\epsilon}}
=D_{\omega}(\mathbf{g}_{\tau},\tau,\mathbf{c},\mathbf{z}).
\end{equation}

Due to different scales and physical meanings, the network uses two regression heads to predict the noise of wrist 6D pose and hand joint angles separately.

\subsubsection{Training objective}
We pair the same $\mathbf{g}_{t}$ separately with a posterior sample $\mathbf{z}_{q}$ and a prior sample $\mathbf{z}_{p}$ for noise prediction. This allows the posterior to reconstruct training grasps and enables the prior, which relies only on the partial observation, to directly drive the decoder. The denoising objectives for the two branches are
\begin{equation}
\begin{aligned}
\mathcal{L}_{\mathrm{denoise}}^{s}
=\mathbb{E}_{t,\boldsymbol{\epsilon}}\big[&
\|\boldsymbol{\epsilon}_{\mathrm{wrist}}
-\widehat{\boldsymbol{\epsilon}}_{\mathrm{wrist}}^{s}\|_{2}^{2}\\
&+\|\boldsymbol{\epsilon}_{\mathrm{hand}}
-\widehat{\boldsymbol{\epsilon}}_{\mathrm{hand}}^{s}\|_{2}^{2}
\big],\quad s\in\{q,p\}.
\end{aligned}
\end{equation}

We encourage the prior distribution to approach the posterior one with latent alignment losses:
\begin{equation}
\mathcal{L}_{\mathrm{KL}}
=D_{\mathrm{KL}}\!\left(
q_{\beta}(\mathbf{z}\mid\mathcal{O},\mathbf{g}_0)
\,\|\,
p_{\alpha}(\mathbf{z}\mid\mathcal{P})
\right),
\end{equation}
\begin{equation}
\mathcal{L}_{\mathrm{align}}
=\left\|\boldsymbol{\mu}_{p}
-\operatorname{sg}(\boldsymbol{\mu}_{q})\right\|_{2}^{2}
+\left\|\log\boldsymbol{\sigma}_{p}^{2}
-\operatorname{sg}(\log\boldsymbol{\sigma}_{q}^{2})\right\|_{2}^{2},
\end{equation}
where $\operatorname{sg}(\cdot)$ denotes stop-gradient. The final objective is
\begin{equation}
\mathcal{L}_{\mathrm{gen}}
=\mathcal{L}_{\mathrm{denoise}}^{q}
+\lambda_{p}\mathcal{L}_{\mathrm{denoise}}^{p}
+\lambda_{\mathrm{KL}}\mathcal{L}_{\mathrm{KL}}
+\lambda_{a}\mathcal{L}_{\mathrm{align}}.
\end{equation}

\subsubsection{Inference}
At test time, the model samples $\mathbf{z}_{p}$ only from $p_{\alpha}(\mathbf{z}\mid\mathcal{P})$ and progressively denoises Gaussian noise into $\widehat{\mathbf{g}}_{0}$ conditioned on $\mathbf{c}_{p}$ and $\mathbf{z}_{p}$.

\subsection{Landmark-based Grasp Retargeting}
\label{subsec:retargeting}

Inspired by these works~\cite{Yuan2025CrossDex, qin2023anyteleop, Iyer2025OpenTeach, zhao2026DexH2R}, we formulate grasp retargeting from source to a target hand as a semantic-landmark fitting problem. Pinky finger is ignored when retargeting to a four-finger target hand.

\subsubsection{Semantic landmark representation}
Given a source hand grasp $\mathbf{g}_{s}$, we define $M$ semantic landmarks $\mathbf{L}_{s}=\{\mathbf{l}_{s}^{i}\}_{i=1}^{M}$ and $\mathbf{L}_{t}=\{\mathbf{l}_{t}^{i}\}_{i=1}^{M}$ on the source and target hands, as illustrated in the middle panel of Fig.~\ref{fig:method}. The target hand landmarks are given by differentiable forward kinematics: $\mathbf{L}_{t}(\mathbf{g}_{t};\mathcal{H}_{t})=F_{\mathcal{H}_{t}}(\mathbf{g}_{t})$.

\subsubsection{Initialization and length compensation}
We construct an initial target grasp $\mathbf{g}_{t}^{0}=[\mathbf{t}_{t}^{0},\mathbf{r}_{t}^{0},\boldsymbol{\theta}_{t}^{0}]$ from the value of the joints of the source hand. To compensate for differences in finger length, we use the middle phalanx of each finger as an anchor and scale the distal-phalanx and fingertip targets of the source hand along their original directions according to the ratio between the middle-phalanx-to-fingertip lengths of the initial target hand and the source hand.

\subsubsection{Landmark fitting}
We fix the source-hand landmarks and optimize the grasp parameters of the target hand using its differentiable kinematics. The overall objective is
\begin{equation}
\begin{aligned}
\mathcal{L}_{\mathrm{ret}}
=&\lambda_{\mathrm{lm}}\mathcal{L}_{\mathrm{lm}}
+\lambda_{\mathrm{dir}}\mathcal{L}_{\mathrm{dir}}
+\lambda_{q}\|\boldsymbol{\theta}_{t}-\boldsymbol{\theta}_{t}^{0}\|_{2}^{2}\\
&+\lambda_{t}\|\mathbf{t}_{t}-\mathbf{t}_{t}^{0}\|_{2}^{2}
+\lambda_{r}\|\mathbf{r}_{t}-\mathbf{r}_{t}^{0}\|_{2}^{2},
\end{aligned}
\end{equation}
where
\begin{equation}
\begin{aligned}
\mathcal{L}_{\mathrm{lm}}&=\operatorname{mean}_{i}\,
w_i\|\mathbf{l}_{t}^{i}-\mathbf{l}_{s}^{i}\|_{2}^{2},\\
\mathcal{L}_{\mathrm{dir}}&=\frac{1}{N}\sum_{f}\left\|
\frac{\mathbf{l}_{t}^{f,\mathrm{tip}}-\mathbf{l}_{t}^{f,\mathrm{mid}}}{\|\mathbf{l}_{t}^{f,\mathrm{tip}}-\mathbf{l}_{t}^{f,\mathrm{mid}}\|}
-\frac{\mathbf{l}_{s}^{f,\mathrm{tip}}-\mathbf{l}_{s}^{f,\mathrm{mid}}}{\|\mathbf{l}_{s}^{f,\mathrm{tip}}-\mathbf{l}_{s}^{f,\mathrm{mid}}\|}
\right\|_{2}^{2}.
\end{aligned}
\end{equation}
Here, $N$ denotes the number of fingers of target hand, $\mathcal{L}_{\mathrm{dir}}$ matches the direction from the middle phalanx to the fingertip for each finger. 

\subsection{Contact Semantics-based Grasp Refinement}
\label{subsec:refinement}

We construct a finger-level semantic contact map from the generated MANO grasp and, using $\widetilde{\mathbf{g}}_{t}$ as the initialization, optimize the wrist pose and joint angles through differentiable forward kinematics of the target hand. The right panel of Fig.~\ref{fig:method} shows the process.

\subsubsection{Finger-semantic contact map}
Let $\mathcal{V}_{f}$ denote the set of vertices belonging to finger $f$ in the MANO mesh. For an object point $\mathbf{p}_{i}$, we compute its nearest distance to the surface of each finger:
\begin{equation}
d_{i,f}=\min_{\mathbf{v}\in\mathcal{V}_{f}}\|\mathbf{p}_{i}-\mathbf{v}\|_{2}.
\end{equation}
If the nearest distance $d_i=\min_f d_{i,f}$ is below a threshold, we treat the corresponding finger as the contact finger of that point and assign the soft contact score $c_i=\exp(-d_i^2/\sigma^2)$. For each finger, points with high scores and sufficient spatial dispersion are selected to form the semantic contact target $\mathcal{T}_{f}$. This is shown as distance query in Fig.~\ref{fig:method}.

\subsubsection{Contact objective}
For a target point $\mathbf{p}_{i}\in\mathcal{T}_{f}$ of finger $f$, let $\mathbf{h}_{j(i)}$ denote the nearest point on the surface of the corresponding finger of the target hand. The contact loss is
\begin{equation}
\mathcal{L}_{\mathrm{con}}=\sum_f\sum_{\mathbf{p}_{i}\in\mathcal{T}_{f}}
\bar c_i\|\mathbf{p}_{i}-\mathbf{h}_{j(i)}\|_2^2.
\end{equation}
This term brings the semantically corresponding finger of the target hand close to the contact region represented by the MANO grasp. The penetration penalty $\mathcal{L}_{\mathrm{pen}}$ is the maximum hand–object penetration distance, which together with pose regularization constrain collision and the stability of the overall configuration.

The final optimization objective is
\begin{equation}
\begin{aligned}
\mathcal{L}_{\mathrm{ref}}={}&\lambda_c\mathcal{L}_{\mathrm{con}}
+\lambda_p\mathcal{L}_{\mathrm{pen}}
+\lambda_q\|\boldsymbol{\theta}-\widetilde{\boldsymbol{\theta}}_t\|_2^2\ \\
&+\lambda_{t}\|\mathbf{t}-\widetilde{\mathbf{t}}_t\|_{2}^{2}
+\lambda_{r}\|\mathbf{r}-\widetilde{\mathbf{r}}_t\|_{2}^{2}.
\end{aligned}
\end{equation}
This ultimately yields a grasp $\mathbf{g}_{\mathrm{robot}}$ that jointly accounts for the retargeted hand shape, finger-level contacts, and collision constraints.

\subsection{Gripper-to-Hand Policy Transfer}
\label{subsec:gripper2dex}
\subsubsection{Source Gripper Policy}
We use PPO~\cite{schulman2017PPO} to train a policy for gripper pick-and-place tasks. The state at time $t$ is
\begin{equation}
\begin{aligned}
\mathbf{s}_t=[&\mathbf{q}_t,\dot{\mathbf{q}}_t,
\boldsymbol{\xi}_t^{e},\mathbf{x}^{g},b_t,
\Delta\mathbf{x}_t^{e\rightarrow g},\boldsymbol{\xi}_t^{o},\Delta\mathbf{x}_t^{e\rightarrow o},
\Delta\mathbf{x}_t^{o\rightarrow g}]
\end{aligned}
\end{equation}
where $\mathbf{q}_t,\dot{\mathbf{q}}_t\in\mathbb{R}^{9}$ denote the positions and velocities of the seven robot-arm joints and two gripper joints; $\boldsymbol{\xi}_t^{e},\boldsymbol{\xi}_t^{o}\in\mathbb{R}^{7}$ denote the poses of the gripper and the object; $\mathbf{x}^{g}$ is the target position; $b_t$ is the grasping state; and the remaining three terms denote the relative positions from the gripper to the goal, from the gripper to the object, and from the object to the goal, respectively. The policy outputs
\begin{equation}
\mathbf{a}_t=[\mathbf{a}_t^{\mathrm{arm}},a_t^{\mathrm{grip}}]\in\mathbb{R}^{8},
\end{equation}
where $\mathbf{a}_t^{\mathrm{arm}}$ denotes the position increments of the seven robot-arm joints and $a_t^{\mathrm{grip}}$ is the gripper open/close command. The policy uses the sparse task reward
\begin{equation}
r_t=\mathbb{I}\!\left(\|\mathbf{x}_t^{o}-\mathbf{x}^{g}\|_2\leq\epsilon_g
\ \land\ \|\dot{\mathbf{q}}_t^{\mathrm{arm}}\|_2\leq\epsilon_v\right),
\end{equation}
and its parameters are frozen after training. Here, $\epsilon_g$ and $\epsilon_v$ denote the position and velocity tolerances, respectively.

\subsubsection{Policy Transfer Method}
\begin{figure}[!htbp]
  \centering
  \includegraphics[width=\columnwidth]{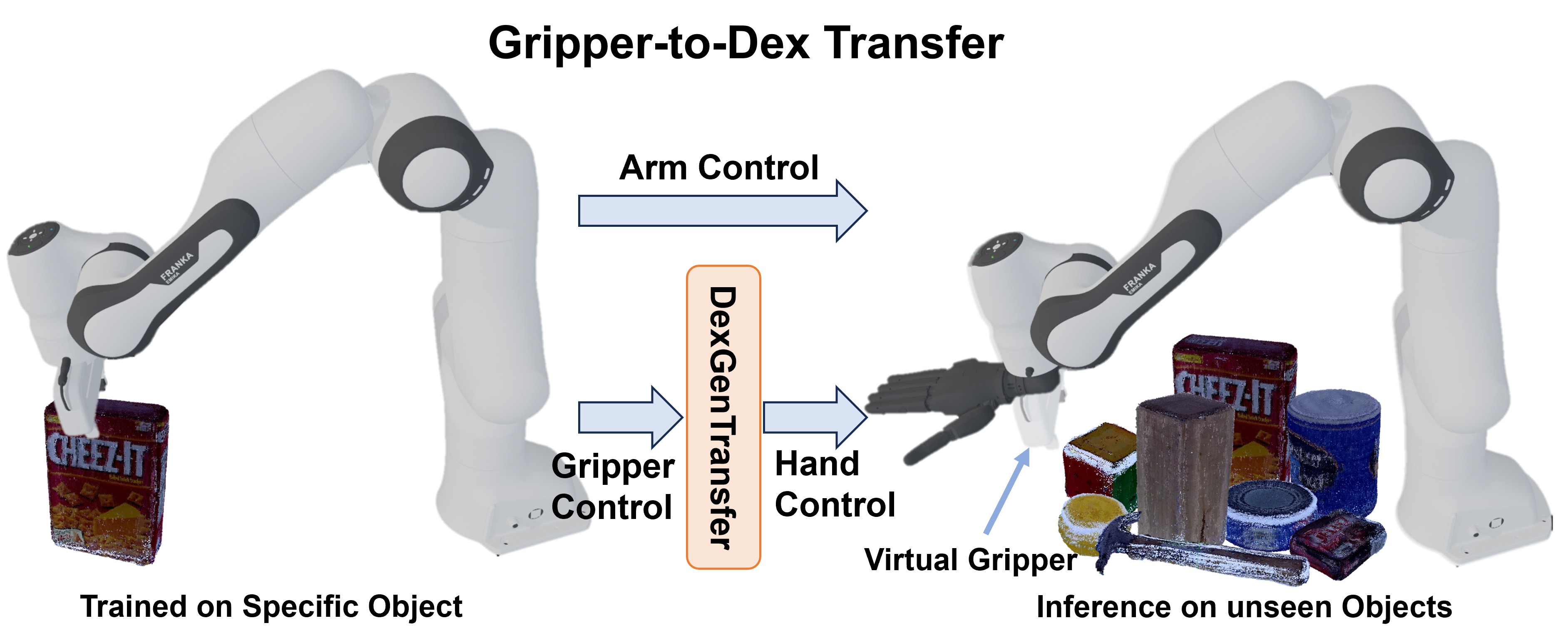}
  \caption{\textbf{Overview of policy transfer.} A gripper policy is trained on the YCB cracker box. At test time, the policy is transferred to a dexterous hand without fine-tuning. A virtual gripper provides the state required by the original policy.}
  \label{fig:gripper2dex}
\end{figure}

A complete task additionally requires the robot arm to approach, lift, and transport the object. We integrate DexGenTransfer into the frozen gripper policy to reuse the arm control capability. Fig.~\ref{fig:gripper2dex} shows the training and transfer process.

At the beginning, DexGenTransfer obtains a $\mathbf{g}_{\mathrm{robot}}$ value. A virtual gripper synchronously maintains the end-effector state required by the gripper policy, thereby preserving its original observation interface. Once the robot has approached the object within a specified threshold, the grasping stage begins and control is temporarily switched to the grasp executor. Inverse kinematics is used to fine-move the robot arm to the predicted wrist pose while the dexterous hand is driven to the target hand shape. After grasping is complete, control of the robot arm is returned to the gripper policy, which continues with lifting and transportation.

\section{EXPERIMENT}

In experiments, we answer the following questions through static analysis, grasping success evaluation and ablation study in simulation, and real-robot experiments:
\begin{enumerate}
    \item[Q1:] How well can DexGenTransfer generate grasps?
    \item[Q2:] Can DexGenTransfer transfer a gripper policy to a dexterous hand policy?
    \item[Q3:] How does each component contribute to our method?
    \item[Q4:] Can DexGenTransfer zero-shot transfer to the real world?
\end{enumerate}

\subsection{Training Dataset}
\label{subsec:training_dataset}

We construct the training set based on DexGraspNet~\cite{Wang2022DexGraspNet}. We first convert the original grasps of ShadowHand into grasps of MANO through the retargeting method in \Cref{subsec:retargeting}.
To adapt them to a tabletop workspace, we jointly rotate each hand--object pair so that the hand approach direction is uniformly sampled within a $15^\circ$ cone centered at $45^\circ$ azimuth, while preserving the relative hand--object pose.
We used an object-disjoint 90/10 split, yielding 1,183,750 training grasps over 4,819 objects and 131,362 validation grasps over 536 objects.

\begin{table}[!htbp]
\caption{Comparison of static grasp quality and mean inference time across different methods and hand types.}
\label{tab:static_metrics}
\centering
\footnotesize
\setlength{\tabcolsep}{1.4pt}
\renewcommand{\arraystretch}{1.25}
\resizebox{\linewidth}{!}{%
\begin{tabular}{l*{13}{c}}
\toprule
Method and hand type & \multicolumn{3}{c}{ContactDB} & \multicolumn{3}{c}{YCB} & \multicolumn{3}{c}{EGAD} & \multicolumn{3}{c}{DexGraspNet} & Mean time \\
\cmidrule(lr){2-4}\cmidrule(lr){5-7}\cmidrule(lr){8-10}\cmidrule(lr){11-13} &
$\epsilon\uparrow$ & Pen. (mm)$\downarrow$ & SR (\%)$\uparrow$ & $\epsilon\uparrow$ & Pen. (mm)$\downarrow$ & SR (\%)$\uparrow$ & $\epsilon\uparrow$ & Pen. (mm)$\downarrow$ & SR (\%)$\uparrow$ & $\epsilon\uparrow$ & Pen. (mm)$\downarrow$ & SR (\%)$\uparrow$ & (s/object)$\downarrow$ \\
\midrule
DGA~\cite{Zhong2025DexGraspAnything}+ShadowHand & 0.0523 & 7.79 & 58.00 & 0.0302 & 8.99 & 39.74 & 0.0649 & 7.72 & 55.10 & 0.0395 & \textbf{4.29} & 83.77 & 0.658 \\
\midrule
DGN 2.0~\cite{Zhang2024DexGraspNet}+LEAP~\cite{shaw2023leaphand} & 0.0126 & 10.2 & 10.00 & 0.0102 & 10.5 & 11.54 & 0.0248 & 7.00 & 34.69 & 0.0120 & 7.91 & 21.46 & 3.76 \\
\midrule
DexDiffuser~\cite{Weng2024DexDiffuser}+Allegro & 0.0173 & \textbf{5.77} & 24.00 & 0.0154 & \textbf{7.97} & 21.79 & 0.0242 & 4.19 & 44.90 & 0.0414 & 5.86 & 60.07 & 0.526 \\
\midrule
GOAG~\cite{merand2026goag}+ShadowHand & 0.0545 & 9.15 & 52.00 & 0.0680 & 9.38 & \textbf{62.82} & 0.0670 & \textbf{4.14} & \textbf{89.80} & 0.0445 & 4.57 & \textbf{83.96} & 7.29 \\
GOAG~\cite{merand2026goag}+Allegro & 0.0596 & 9.79 & 44.00 & \textbf{0.0717} & 10.3 & 51.28 & 0.0736 & 4.65 & \textbf{89.80} & 0.0531 & 4.86 & 82.28 & 7.44 \\
\midrule
DRO~\cite{Wei2025DROGrasp}+ShadowHand & 0.0376 & 9.75 & 34.00 & 0.0589 & 10.2 & 43.59 & 0.0725 & 6.02 & 65.31 & 0.0369 & 7.42 & 47.57 & 0.898 \\
DRO~\cite{Wei2025DROGrasp}+Allegro (left) & 0.0389 & 10.6 & 34.00 & 0.0493 & 10.2 & 30.77 & 0.0466 & 5.98 & 59.18 & 0.0375 & 7.46 & 50.00 & \textbf{0.458} \\
\midrule
DexGenTransfer+ShadowHand & 0.0687 & 8.30 & \textbf{62.00} & 0.0695 & 9.71 & 60.26 & 0.0764 & 6.55 & 75.51 & 0.0546 & 5.97 & 76.49 & 3.97 \\
DexGenTransfer+LEAP~\cite{shaw2023leaphand} & 0.0339 & 11.3 & 22.00 & 0.0344 & 10.6 & 35.90 & 0.0587 & 7.28 & 53.06 & 0.0360 & 8.31 & 50.56 & 3.59 \\
DexGenTransfer+Allegro & 0.0316 & 8.63 & 40.00 & 0.0326 & 9.90 & 30.77 & 0.0528 & 7.05 & 46.94 & 0.0323 & 7.02 & 50.00 & 3.53 \\
DexGenTransfer+Sharpa Wave & \textbf{0.0770} & 9.01 & \textbf{62.00} & 0.0713 & 9.84 & 57.69 & \textbf{0.0824} & 6.23 & 75.51 & \textbf{0.0563} & 5.84 & 76.12 & 3.99 \\
DexGenTransfer+Wuji Hand & 0.0716 & 8.96 & 56.00 & 0.0615 & 9.90 & 55.13 & 0.0757 & 6.36 & 75.51 & 0.0490 & 5.81 & 75.37 & 3.81 \\
\bottomrule
\end{tabular}%
}
\end{table}

\subsection{Static Grasp Evaluation}
\label{subsec:static_grasp_evaluation}

We generate one grasp for each of 50, 78, 49, and 536 objects from ContactDB~\cite{Brahmbhatt2019ContactDB}, YCB~\cite{Calli2015YCB}, EGAD~\cite{Morrison2020EGAD}, and DexGraspNet~\cite{Wang2022DexGraspNet} respectively. To address Q1, we consider force closure, object penetration and static success rate. All experiments were conducted on an NVIDIA A100 GPU.

Force-closure quality is measured using the Ferrari--Canny metric $\epsilon$~\cite{Ferrari1992FC}, and object penetration is measured by the maximum hand--object penetration distance $d_{pen}$, with a tolerance of $d=4$ mm to account for deformation during grasping. We evaluate these metrics on the training grasps and set their thresholds to retain 85\% of grasps for each individual criterion. Accordingly, we set $\epsilon=0.00175$ and $d_{pen}=7.56$ mm as success thresholds.

We select five policies designed for specific robotic hands as baselines against our policy: DexGrasp Anything (DGA)~\cite{Zhong2025DexGraspAnything} uses physics-guided diffusion model for ShadowHand; DexGraspNet (DGN) 2.0~\cite{Zhang2024DexGraspNet} predicts local graspness for LEAP Hand; DexDiffuser~\cite{Weng2024DexDiffuser}, a diffusion-based grasp sampler for Allegro; GOAG~\cite{merand2026goag} models feasible contact surfaces; and DRO-Grasp~\cite{Wei2025DROGrasp}, which represents robot--object interactions.

Tab.~\ref{tab:static_metrics} compares different methods across four datasets, with baselines evaluated using the same hand embodiment as DexGenTransfer. With ShadowHand, DexGenTransfer achieves the highest force-closure quality on all four datasets, although its success rate is not always the highest. With Allegro, despite lower success rates than GOAG, DexGenTransfer reduces inference time by 52.6\%. Compared with DexGraspNet 2.0 using LEAP Hand, it improves both force-closure quality and success rate across all datasets.

We further evaluate DexGenTransfer across five hands. Sharpa Wave achieves the highest force-closure quality, while ShadowHand has the highest success rate. Nevertheless, five-finger hands generally outperform four-finger hands, possibly because the morphological gap between four-finger hands and the MANO limits the transfer. Despite variations in performance, DexGenTransfer remains compatible with diverse hand embodiments.

The average inference times of DexGenTransfer are 0.482 s for 100-step backbone denoising, 2.325 s for 50-step retargeting and 0.925 s for 10-step refinement.

\subsection{Grasp-and-Lift in Simulation}
\label{subsec:grasp-and-lift_in_simulation}
Beyond static metrics, we evaluate grasp execution using both free-hand lifting and arm-mounted pick-and-place, where the latter introduces practical kinematic and workspace constraints.

\subsubsection{Free-hand Grasp-and-Lift}
To further answer Q1, we built a simulation environment using SAPIEN~\cite{Xiang2020SAPIEN} and ManiSkill~\cite{gu2023maniskill2} and performed free-hand grasp-and-lift experiments. The evaluation uses the same datasets as \Cref{subsec:static_grasp_evaluation}. We tested Allegro, ShadowHand, Sharpa Wave, and Wuji Hand. 

The 6D pose of the wrist is initialized to its target values. During execution, the fingers first close from the initial state to the target state. The wrist is then lifted by 10 cm along the $+z$ direction of the world frame. A successful grasp must satisfy all four conditions: 1. at least two fingers establish valid contact; 2. the contacts have sufficient enclosure; 3. the maximum penetration does not exceed 4 mm; 4. the slip of object does not exceed 1 cm over three simulation steps.

\begin{table}[!htbp] 
\caption{Grasp-and-lift success rates (\%) on datasets.}
\label{tab:grasp_lift}
\centering
\small
\setlength{\tabcolsep}{8pt}
\renewcommand{\arraystretch}{1.2}
\begin{tabular}{lcccc} 
\toprule Method and hand type & ContactDB & YCB & EGAD & DexGraspNet \\ 
\midrule DexDiffuser~\cite{Weng2024DexDiffuser}+Allegro & 50.00 & 35.90 & 75.51 & 53.73 \\ 
\midrule GOAG~\cite{merand2026goag}+ShadowHand & 44.00 & 51.28 & 20.41 & 22.76 \\ 
GOAG~\cite{merand2026goag}+Allegro & 46.00 & 43.59 & 26.53 & 29.85 \\
\midrule DexGenTransfer+ShadowHand & 54.00 & 62.82 & 65.30 & 57.83 \\ 
DexGenTransfer+Allegro & 56.00 & 66.67 & \textbf{77.55} & 60.82 \\ 
DexGenTransfer+Sharpa Wave & 52.00 & 64.10 & 73.47 & 59.70 \\ 
DexGenTransfer+Wuji Hand & \textbf{72.00} & \textbf{67.95} & \textbf{77.55} & \textbf{70.90} \\ 
\bottomrule 
\end{tabular}
\end{table}

We select only external policies that suit the tabletop robot workspace as baselines. Tab.~\ref{tab:grasp_lift} shows results of the experiment. For each specific hand type, DexGenTransfer outperforms the other baselines on all datasets. Meanwhile, DexGenTransfer generates executable grasps across hand types: Wuji Hand achieves the highest success rates on ContactDB, YCB, and DexGraspNet, while Allegro and Wuji Hand tie for the highest success rate on EGAD.

\subsubsection{Arm-mounted Pick-and-Place}

We evaluate the complete pick-and-place task on YCB objects which answers Q2. We train the gripper policy using only the cracker box, as shown in the left side of Fig.~\ref{fig:gripper2dex}. Using the same robot arm, we compare the original Panda gripper with the transferred Sharpa Wave hand on 53 YCB objects.

The experimental results show that the original gripper policy can complete the task only for the cracker box and the geometrically similar sugar box. After policy transfer, the number of successful completed tasks increases from 2 to 25, the right side of Fig.~\ref{fig:gripper2dex} shows some of the success objects. This result demonstrates that DexGenTransfer can generate practical robotic grasps, and the transferred policy can reuse the control capability of an existing gripper policy over the robot arm. Benefiting from the dexterous grasping capability, the original policy also exhibits a degree of generalization to unseen objects.

\subsection{Ablation Study}

To investigate the role of each component in DexGenTransfer and answer Q3, we conduct ablation experiments under MANO grasp. Modules ablated in each group are shown in Tab.~\ref{tab:ablation}, where PPC denotes the partial point cloud pathway, CPC denotes the complete point cloud pathway, LA denotes the latent alignment loss, and RF denotes contact semantics-based refinement.
The ablation study uses the same static metrics and test datasets as in \Cref{subsec:static_grasp_evaluation}.

\begin{table}[!htbp]
\caption{Ablation study under MANO representation.}
\label{tab:ablation}
\centering
\small
\setlength{\tabcolsep}{1.5pt}
\renewcommand{\arraystretch}{1.25}
\resizebox{\linewidth}{!}{%
\begin{tabular}{*{16}{c}}
\hline
PPC & CPC & LA & RF & \multicolumn{3}{c}{ContactDB} & \multicolumn{3}{c}{YCB} & \multicolumn{3}{c}{EGAD} & \multicolumn{3}{c}{DexGraspNet} \\
\cline{5-7}\cline{8-10}\cline{11-13}\cline{14-16}
 & & & & $\epsilon\uparrow$ & Pen. (mm)$\downarrow$ & SR (\%)$\uparrow$ & $\epsilon\uparrow$ & Pen. (mm)$\downarrow$ & SR (\%)$\uparrow$ & $\epsilon\uparrow$ & Pen. (mm)$\downarrow$ & SR (\%)$\uparrow$ & $\epsilon\uparrow$ & Pen. (mm)$\downarrow$ & SR (\%)$\uparrow$ \\
\hline
$\checkmark$ &  &  &  & 0.0543 & 10.3 & 36.00 & 0.0536 & 10.9 & \textbf{51.28} & 0.0724 & 7.36 & 65.31 & 0.0455 & 6.83 & 61.75 \\
$\checkmark$ & $\checkmark$ &  &  & 0.0564 & 10.2 & 42.00 & 0.0543 & 10.9 & 47.44 & 0.0667 & 7.40 & 59.18 & 0.0447 & \textbf{6.54} & 65.67 \\
$\checkmark$ & $\checkmark$ & $\checkmark$ &  & 0.0589 & 10.1 & 50.00 & 0.0523 & \textbf{7.18} & 46.15 & 0.0715 & 7.20 & 71.43 & 0.0434 & 6.74 & 64.37 \\
$\checkmark$ & $\checkmark$ & $\checkmark$ & $\checkmark$ & \textbf{0.0771} & \textbf{9.99} & \textbf{52.00} & \textbf{0.0819} & 11.4 & \textbf{51.28} & \textbf{0.0929} & \textbf{7.08} & \textbf{77.55} & \textbf{0.0609} & 6.72 & \textbf{71.64} \\
\hline
\end{tabular}%
}
\end{table}

As shown in Tab.~\ref{tab:ablation}, adding CPC and LA yields dataset-dependent improvements in grasp quality, with notable SR gains on ContactDB, EGAD and DexGraspNet. The inclusion of RF further improves performance across all four datasets, particularly in force-closure and SR, while maintaining comparable penetration levels. These results demonstrate the importance of combining all four components, with RF providing substantial gains in grasp stability and success rate.

\subsection{Real-robot Experiment}

\begin{figure}[!htbp]
  \centering
  \includegraphics[width=\textwidth]{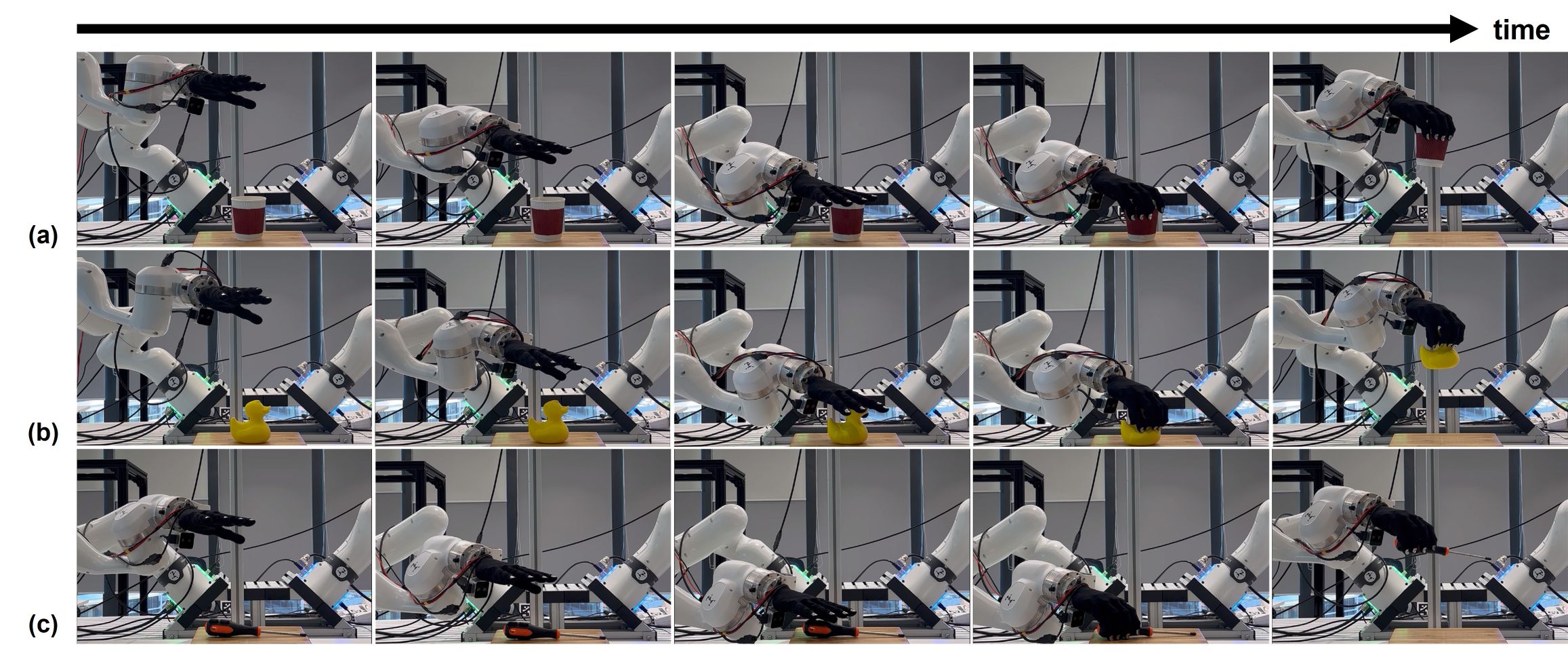}
  \caption{\textbf{Real-world grasping examples.} From top to bottom: grasping (a) paper cup, (b) toy duck and (c) screwdriver. From left to right: observation, approach, grasp and lift.}
  \label{fig:real_exp}
\end{figure}

\begin{figure}[!htbp]
  \centering
  \begin{subfigure}[b]{0.48\columnwidth}
    \centering
    \includegraphics[width=\linewidth]{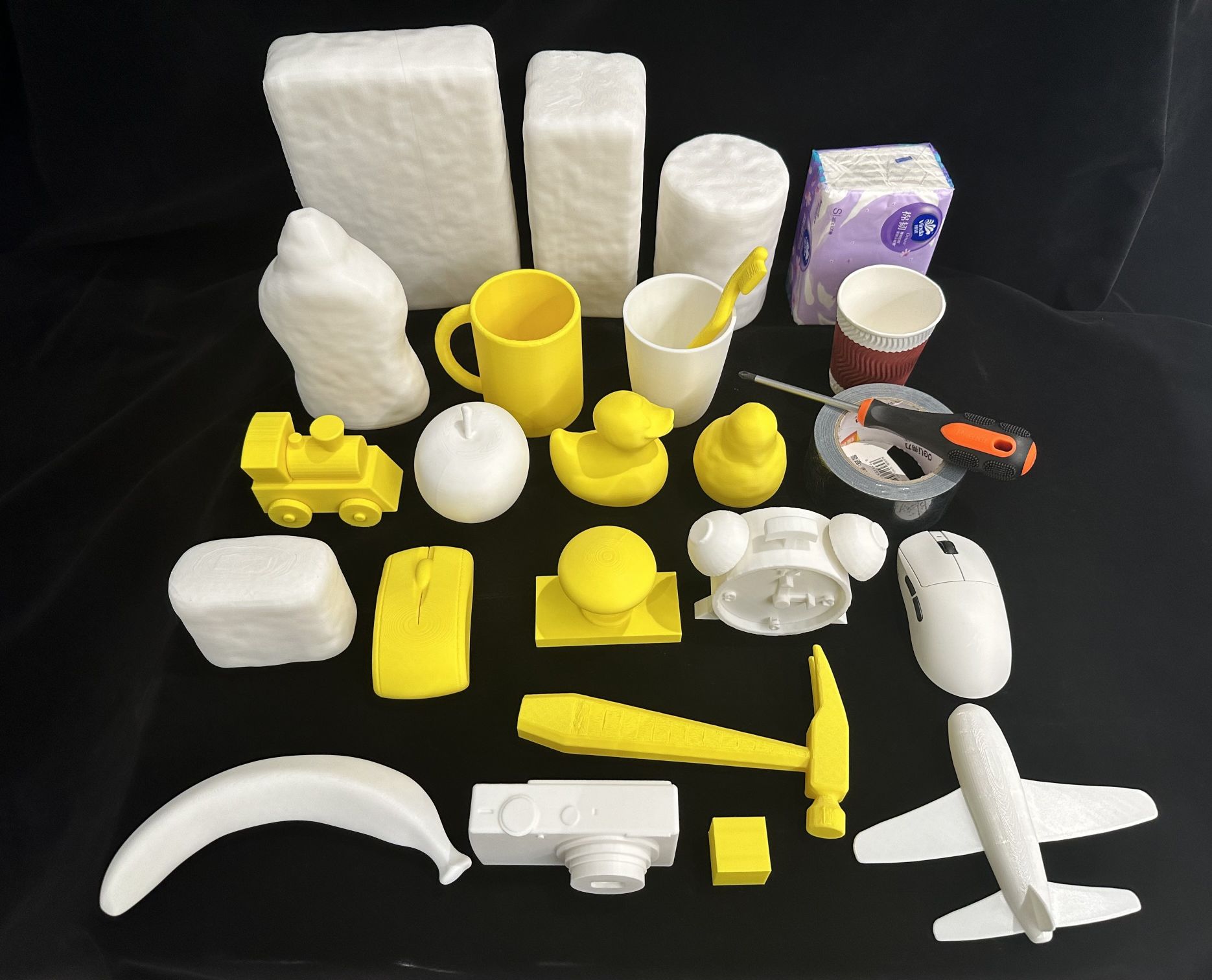}
    \caption{25 objects}
    \label{fig:objects}
  \end{subfigure}
  \hfill
  \begin{subfigure}[b]{0.465\columnwidth}
    \centering
    \includegraphics[width=\linewidth]{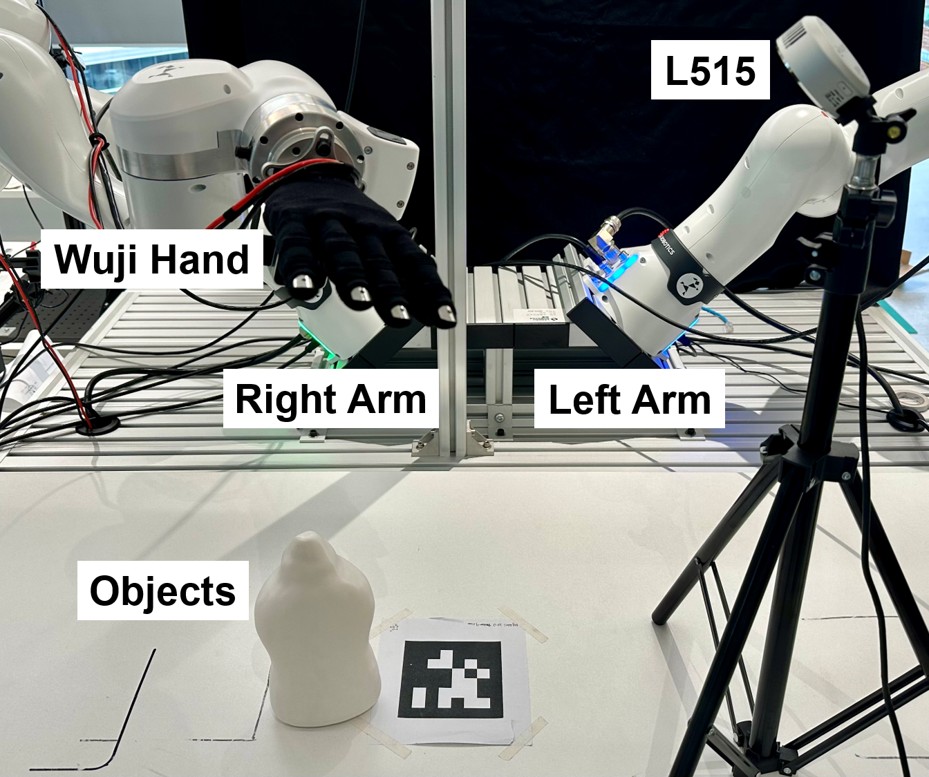}
    \caption{Experiment setup}
    \label{fig:setup}
  \end{subfigure}
  \caption{\textbf{Real-world experiment setups.}}
  \label{fig:real-world}
\end{figure}

A real-world experiment was carried out to answer Q4. The real-robot platform consists of a Franka FR3 robot arm and a 20-DoF Wuji Hand. We set an Intel RealSense L515 at fixed positions to capture the scene and filter out the partial object point cloud. We selected 25 objects with substantially different shapes for grasping tests, achieving a grasp success rate of 76\%. 
Fig.~\ref{fig:real-world} shows the setup of real-world experiment and 
Fig.~\ref{fig:real_exp} shows some selected grasp process. The experimental results demonstrate that DexGenTransfer can be deployed to the real world without fine-tuning. Videos of grasps can be found in supplementary materials.

\section{CONCLUSION}

This work presents DexGenTransfer, a cross-hand dexterous grasping framework that decouples shared grasp generation from target-hand adaptation. Multi-stage experiments validate the effectiveness of DexGenTransfer for grasp generation and its zero-shot deployment on a real-robot platform. The gripper-to-dexterous-hand transfer reuses the arm control capability of the gripper policy. 

Despite its cross-embodiment capability, DexGenTransfer has several limitations. The constrained approach direction reduces grasp-pose diversity, while the MANO representation and hand-crafted landmark correspondences may limit adaptation to morphologically distinct hands. Future work will focus on accelerating retargeting and refinement, as well as evaluating the method in dynamic tasks and across more robotic hands.

\FloatBarrier
\bibliographystyle{IEEEtranBST/IEEEtran}
\bibliography{citation}

\end{document}